\documentclass{ceurart}

\usepackage{listings}
\usepackage{microtype}
\usepackage{booktabs}
\usepackage{tabularx}
\usepackage{multirow}
\usepackage{makecell}
\usepackage{xcolor}
\usepackage{tikz}
\usepackage{pgfplots}
\pgfplotsset{compat=1.18}
\usepackage{subcaption}
\usepackage{graphicx}
\usepackage{enumitem}
\usepackage{amsmath}
\usepackage{amssymb}
\usepackage{hyperref}
\hypersetup{colorlinks=true, linkcolor=blue!50!black, citecolor=blue!50!black, urlcolor=blue!50!black}

\definecolor{good}{RGB}{0,120,0}
\definecolor{bad}{RGB}{180,0,0}
\definecolor{neutral}{RGB}{120,120,120}
\newcommand{\plus}[1]{\textcolor{good}{+#1}}
\newcommand{\minus}[1]{\textcolor{bad}{$-$#1}}

\begin{document}
\setcounter{secnumdepth}{3}

\sloppy  
\hyphenpenalty=1000  

\copyrightyear{2026}
\copyrightclause{Copyright for this paper by its authors. Use permitted under Creative Commons License Attribution 4.0 International (CC BY 4.0).}

\conference{CLEF 2026 Working Notes, 21--24 September 2026, Jena, Germany}

\title{FAU CAAI at FathomNetCLEF 2026: Multi-Architecture Ensembling with Distribution-Aware Test-Time Augmentation}

\author[1]{Dan Zimmerman}[%
    orcid=0009-0000-2094-4971,
    email=dzimmerman2021@fau.edu,
]
\cormark[1]
\author[1]{Shruti Shukla}[%
    email=sshukla2020@fau.edu,
]
\author[1]{George Sklivanitis}[%
    email=gsklivanitis@fau.edu,
]

\address[1]{Center for Connected Autonomy and Artificial Intelligence (FAU CAAI) \\ Florida Atlantic University, Boca Raton, FL 33431, USA}

\cortext[1]{Corresponding author.}

\begin{abstract}
We describe our entry to the FathomNetCLEF 2026 challenge, which targets object detection in deep-sea marine imagery under
positive--unlabeled (PU) supervision and a substantial train/test distribution mismatch. Through a 5-week sprint we identify
three large positive levers: (i) supplementing the 6{,}463-image competition train set with V1 external mining of FathomNet
($+0.153$ mAP@[.5:.95] over baseline), (ii) including FathomNet HuggingFace MBARI VARS-pretrained YOLO models as
\emph{zero-shot} ensemble members ($+0.022$ for the single best member, $+0.032$ aggregate over all three), and (iii) multi-scale test-time augmentation (TTA) at resolutions that match the
test set's native bimodal distribution ($+0.004$). The third lever derives from a structural observation: by parsing
\verb|coco_url| fields, the train set is hosted on cloudfront/hurlimage with images from Schmidt Ocean Institute and NOAA
cruises only, while the test set is exclusively MBARI VARS framegrabs at two resolutions (720{$\times$}486 and
1920{$\times$}1080). Soft-NMS multi-architecture ensembling at $\sigma{=}0.7$ over 21 prediction streams achieves
mAP \textbf{0.3035} on the public leaderboard and \textbf{0.2964} on the final private leaderboard, ranking 2nd of 102
teams on both splits --- our public-guided design choices did not overfit the public split. For transparency we also report a post-deadline late submission rebuilt without one
ensemble member that had been trained on Claude-API-relabeled test images: that 14-model variant scores \textbf{0.3031}
($-0.0004$, Section~\ref{sec:compliance}). The competition rules permit ``transforming/relabeling provided data''
\cite{forum_laura_rules}; the use of self-labeled test images falls within the broad phrasing but the test-vs-training-data
boundary is rule-ambiguous, and we document both numbers. We surface an ensemble-pruning finding: a member's standalone
proxy F1 is rank-anti-correlated with its ensemble contribution (Spearman $\rho{=}-0.74$, $p{=}0.0017$) --- the
highest-F1 model supplies 0.6\% of fused detections, the three lowest-F1 RT-DETR variants 65.8\% --- so pruning by
standalone metrics is actively misleading here; we frame this as a hypothesis given the proxy's instability. We
additionally catalogue extensive negative results, including fine-tuning MBARI checkpoints on V1+self-labeled-test data
($-0.025$) and TTA at non-native scales ($-0.0035$ to $-0.0038$).
\end{abstract}


\maketitle

\section{Introduction}

The FathomNetCLEF 2026 challenge \cite{fathomnetclef2026,fathomnet2026overview} is a positive-unlabeled (PU) object detection task in deep-sea
marine imagery, hosted as part of LifeCLEF 2026 \cite{lifeclef2026} at CLEF and CVPR-FGVC. Participants are given 6{,}463
expert-annotated images covering 32 organism categories, with the goal of producing bounding-box detections on a held-out
1{,}425-image test set. The task carries three structural challenges that distinguish it from typical detection benchmarks:

\begin{enumerate}[leftmargin=*]
  \item \textbf{PU supervision.} Training annotations are incomplete by design: biologists label only what they specialize in,
    so 62.5\% of training images have only one of multiple visible categories annotated. Treating unlabeled regions as
    confirmed background poisons the detector.
  \item \textbf{Train/test distribution mismatch.} As we show in
    Section~\ref{sec:dataset}, the test set is sourced from
    a fundamentally different institution (Monterey Bay Aquarium Research Institute, MBARI; their Video Annotation and
    Reference System, VARS) than the training set
    (Schmidt Ocean Institute and NOAA cruises). Resolutions, cameras, lighting, and species frequency all differ.
  \item \textbf{Long-tail class distribution.} Annotation counts span four orders of magnitude (urchin: 5{,}723; sea slug:
    7), and 14 of the 32 categories have fewer than 100 annotations. Six categories are essentially undetectable across our
    entire 15-model ensemble (Section~\ref{sec:results}).
\end{enumerate}

The competition metric is mAP@[.50:.95] (mean average precision averaged over IoU thresholds 0.5--0.95 in 0.05 steps,
the standard {\sc Microsoft COCO} convention~\cite{lin2014coco}), which
is rank-based per category. Confidence calibration is irrelevant; only the order of detections within each category matters.

\paragraph{Our contributions.}
\begin{itemize}[leftmargin=*]
  \item A multi-stream ensemble pipeline reaching Kaggle mAP \textbf{0.3035} on the public leaderboard and
    \textbf{0.2964} on the final private leaderboard --- ranking second of 102 teams on both splits (and 0.3031 on the
    public split for a 14-model variant that omits one member trained on Claude-relabeled test imagery, reported for
    transparency in Section~\ref{sec:compliance}).
  \item An empirical demonstration that \emph{including} MBARI VARS-pretrained YOLO models as \emph{zero-shot} (ZS)
    ensemble members (with no fine-tuning on competition data) is the second-largest single intervention in our pipeline (+0.022),
    and that fine-tuning the same checkpoints on the competition data destroys this effect ($-0.025$).
  \item A test-time augmentation strategy targeted at the test set's \emph{native} bimodal resolution distribution (720 and
    1920 pixels longest dimension), gaining $+0.004$ where TTA at intermediate scales (1024, 1536) actively hurts
    ($-0.0035$ to $-0.0038$).
  \item \textbf{An ensemble-pruning finding for PU detection:} a member's standalone proxy F1 is rank-anti-correlated
    with its per-class top-K ensemble contribution (Spearman $\rho{=}-0.74$, $p{=}0.0017$). The highest-F1 single model
    supplies 0.6\% of credits while the three lowest-F1 RT-DETR variants supply 65.8\%, and an F1-guided prune of the
    bottom three members cost $-0.0026$ Kaggle while shedding 33\% of credits --- so standalone metrics actively misrank
    members for pruning. We frame this as a hypothesis given the proxy's empirical instability; the full analysis is in
    Section~\ref{sec:anticorr}.
  \item An extensive catalogue of negative results spanning external data scaling, label completion, classifier rerank, and
    multi-scale TTA, all of which we believe are useful to the community.
\end{itemize}

\section{Related Work}

\paragraph{Object detection architectures.}
Our ensemble draws from the DETR family (DETR \cite{carion2020detr}, RT-DETR \cite{rtdetr2024}, DINO \cite{dino2022},
DDQ-DETR \cite{ddq2023}, RF-DETR \cite{rfdetr2025}), each producing dense set predictions without anchor matching, plus
Florence-2 \cite{florence2024} as a generative seq2seq detector.
We deliberately exclude anchor-based YOLO variants from our trained members; preliminary experiments showed YOLO11x is hurt
more by PU contamination than DETR-family models in this domain (standalone Kaggle 0.154 versus 0.234).
We do, however, use YOLO-based MBARI VARS pretrained checkpoints (released by FathomNet on
HuggingFace \cite{fathomnet_hf2025}) as zero-shot ensemble members, exploiting their pretraining distribution match with
the competition test set.

\paragraph{Multi-architecture ensembling.}
Soft-NMS \cite{bodla2017softnms} provides a permissive alternative to hard non-maximum suppression that decays overlapping
box scores rather than dropping them. We apply per-class Soft-NMS over pooled prediction CSVs from heterogeneous
detectors. Weighted Box Fusion (WBF) \cite{solovyev2021wbf} consistently \emph{degraded} localization in this domain
(Section~\ref{sec:negative_results}). Reweighting-before-fusion alternatives --- Non-Maximum Weighted (NMW)~\cite{zhou2017nmw}
and calibration-aware methods --- are left as future work (Section~\ref{sec:future_work}).

\paragraph{Positive-unlabeled detection.}
Standard supervised detection treats unlabeled regions as background; under PU supervision this is incorrect. Recent work
on PU object detection \cite{xu2023pudet, yang2020puobjdet} addresses this with confidence-aware losses or explicit
unobserved-region modeling. We adopt a simpler approach: training architectures known to be more robust to label noise
(set-prediction DETR variants), short training schedules ($\leq$12 epochs to avoid PU overfitting), and inference-time
ensembling that lets architecturally diverse members vote on each test image.

\paragraph{Test-time augmentation and native-resolution inference.}
Multi-scale TTA is well established \cite{simonyan2015vgg}; standard practice is to infer at $\pm 20\%$ of the
training resolution. Closer to our setting, Van Etten's YOLT \cite{vanetten2018yolt} showed that single-scale
downsampling of high-resolution overhead imagery degrades small-object localization, motivating multi-scale ``look twice''
inference. Akyon \emph{et al.}\ proposed SAHI~\cite{akyon2022sahi} for sliced inference on large-format images;
recent work on adaptive slicing (e.g., ASAHI~\cite{zhang2023asahi}) trades fixed grid tiling for resolution-aware slicing
with improved post-processing. We show in Section~\ref{sec:methodology} that the standard ``$\pm 20\%$ of training
resolution'' heuristic is poorly suited to test sets with strongly bimodal native resolutions: TTA gains require at least
one scale that natively matches a test cluster.

\paragraph{Source-free and zero-shot domain adaptation for detection.}
A growing line of work addresses train/test detector mismatch via source-free domain adaptation (SFDA) using mean-teacher
self-training~\cite{tarvainen2017meanteacher} with vision foundation model (VFM) feature alignment~\cite{liu2024sfda,he2024vfm}, or via dual-source
pseudo-label fusion~\cite{huang2024dualsource} --- relevant alternatives that would make strong baselines. Our zero-shot
ensembling of MBARI VARS-pretrained checkpoints is simpler and complementary: we exploit publicly-available
in-distribution pretrained weights rather than adapting an out-of-distribution detector at test time. Notably,
VFM-assisted pseudo-label fusion explicitly debiases agreement-based labels to avoid the shared false-positive (FP)
failure mode we observed in cross-architecture label completion. Weight-space ensembling (WiSE-FT~\cite{wortsman2022wiseft})
interpolates a zero-shot and a fine-tuned model to recover robustness under shift; WiSE-FT between an MBARI ZS checkpoint
and a V1-fine-tuned descendant is a natural baseline we note as future work.

\paragraph{Long-tailed and frequency-aware semi-supervised learning.}
The 32-category long-tail in FathomNetCLEF spans four orders of magnitude in annotation count. Recent long-tailed
semi-supervised approaches such as LoFT~\cite{wei2024loft} and frequency-aware sampling could in principle mitigate the
head/tail imbalance without overfitting to PU noise. We did not adopt these methods in our pipeline due to
deadline-window constraints; we discuss this as future work in Section~\ref{sec:future_work}.

\paragraph{Generative augmentation.}
Recent work on diffusion-based dataset augmentation \cite{trabucco2023diffusionaug, dunlap2023bigaug} is appealing for
PU detection where additional labeled data is expensive. We considered NVIDIA NeMo DataDesigner's image-to-image editing
pipeline (FLUX 2 Pro \cite{flux2024} as the generation backbone) at the suggestion of an advisor.
However, we identify three structural obstacles for this competition: (i) FLUX is not pretrained on deep-sea imagery and
generates off-distribution synthetic content; (ii) bounding-box preservation under diffusion editing is unsolved without
ControlNet-style~\cite{zhang2023controlnet} conditioning; (iii) auto-labeling via cross-architecture or vision-language
model (VLM) agreement is unreliable in this domain --- our cross-architecture label-completion experiment scored
standalone Kaggle $0.167$ vs.\ $0.234$ baseline (Section~\ref{sec:negative_results}).
We instead pursue MBARI-VARS-pretrained zero-shot members as the equivalent ``in-distribution'' lever without synthetic
generation.

\section{Dataset Analysis}\label{sec:dataset}

The FathomNetCLEF 2026 dataset comprises 6{,}463 annotated training images and 1{,}425 held-out test images across 32
organism categories with non-contiguous category IDs.
A structural train/test distribution mismatch is fundamental to this competition's difficulty. Image URLs in
\verb|coco_url| fields expose host, cruise, and platform metadata; we parse these to derive a complete characterization
of the train/test mismatch, and we extend the analysis with our own resolution-bucket statistics.

\subsection{Train Set Composition}

We parse the \verb|coco_url| field of each training image in \verb|data/train_dataset.json|. The 6{,}463 training images
come from exactly two hosts and three cruises, summarized in Table~\ref{tab:train_composition}.

\begin{table}[htbp]
\centering
\caption{Train set composition (6{,}463 images, 22{,}225 annotations) derived by parsing \texttt{coco\_url} fields.
Sources: Schmidt Ocean Institute (SOI) and NOAA Office of Ocean Exploration and Research (OER); ``R/V'' = research vessel.
Only two distinct image resolutions occur in the training set.}
\label{tab:train_composition}
\renewcommand{\arraystretch}{1.05}
\setlength{\tabcolsep}{4pt}
\small
\begin{tabular}{lrll}
\toprule
\textbf{Source / Cruise} & \textbf{Count} & \textbf{Resolution} & \textbf{Host} \\
\midrule
SOI FK190726 (R/V Falkor)            & 3{,}048 & 3840$\times$2160 (4K) & cloudfront \\
NOAA OER EX1702 (Okeanos Explorer)   & 1{,}685 & 1920$\times$1080      & cloudfront \\
NOAA D2-EX2301 (Deep Discoverer)     & 1{,}730 & 1920$\times$1080      & hurlimage \\
\midrule
\textbf{Total}                       & \textbf{6{,}463} & \textbf{2 sizes} & \textbf{0\% MBARI} \\
\bottomrule
\end{tabular}
\end{table}

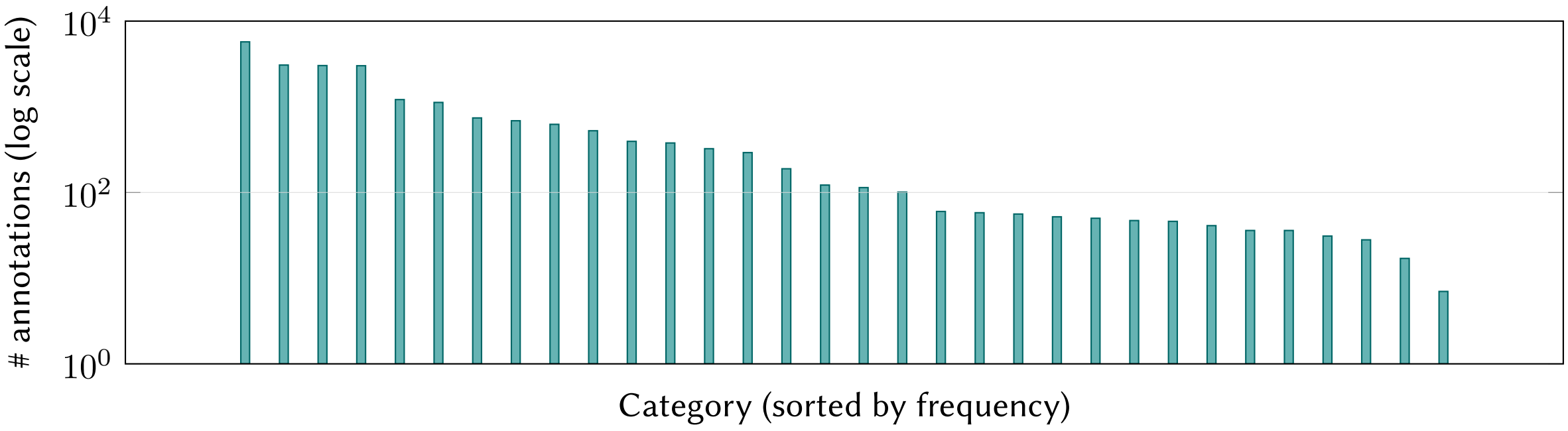
\begin{figure}[htbp]
\centering
\begin{tikzpicture}
\begin{semilogyaxis}[
    width=\columnwidth,
    height=5cm,
    ybar,
    bar width=2.5pt,
    ylabel={\# annotations (log scale)},
    xlabel={Category (sorted by frequency)},
    ymin=1,
    ymax=10000,
    xtick=\empty,
    legend cell align=left,
    grid=both,
    grid style={line width=.1pt, draw=gray!30},
    axis on top,
]
\addplot[fill=teal!60, draw=teal!80!black] coordinates {
    (1, 5723)  (2, 3069)  (3, 3026)  (4, 3013)  (5, 1213)  (6, 1124)
    (7, 741)   (8, 687)   (9, 624)   (10, 525)  (11, 395)  (12, 378)
    (13, 324)  (14, 292)  (15, 189)  (16, 122)  (17, 114)  (18, 101)
    (19, 60)   (20, 58)   (21, 56)   (22, 52)   (23, 50)   (24, 47)
    (25, 46)   (26, 41)   (27, 36)   (28, 36)   (29, 31)   (30, 28)
    (31, 17)   (32, 7)
};
\end{semilogyaxis}
\end{tikzpicture}
\caption{Train-set annotation count per category (log scale, sorted by frequency), computed from the 22{,}225
competition train annotations. The distribution spans four orders of magnitude, from urchin (5{,}723) to sea slug (7).}
\label{fig:class_distribution}
\end{figure}

The training set contains zero MBARI-sourced imagery. Annotations exhibit severe long-tail imbalance (Figure
\ref{fig:class_distribution}) and 62.5\% of training images have only a single category labeled despite multiple
organisms typically being present.

\subsection{Test Set Composition}

The test set is, in contrast, sourced exclusively from \texttt{database.fathomnet.\allowbreak org/static/m3/\allowbreak framegrabs/...},
with the remotely operated vehicle (ROV) platform encoded in the URL path. Five MBARI ROVs contribute (Doc Ricketts: 1{,}221 images / 86\%, Ventana: 138 / 10\%,
Tiburon: 38 / 3\%, Mini ROV: 18 / 1\%, i2MAP: 10 / 1\%). Resolutions are far more varied than the training set:

\begin{table}[htbp]
\centering
\caption{Test set resolution distribution. Bimodal at 720 and 1920 pixels longest dimension; \emph{no} test images at
intermediate resolutions.}
\label{tab:test_resolutions}
\small
\begin{tabular}{lrr}
\toprule
\textbf{Longest-dim bucket} & \textbf{Count} & \textbf{\%} \\
\midrule
$\leq$ 720             & 208 & \textbf{14.6\%} \\
721--1024              & 0   & 0\% \\
1025--1280             & 0   & 0\% \\
1281--1536             & 0   & 0\% \\
1537--1920             & 1{,}207 & \textbf{84.7\%} \\
$>$ 1920              & 10  & 0.7\% \\
\midrule
\textbf{Total}        & \textbf{1{,}425} & 100\% \\
\bottomrule
\end{tabular}
\end{table}

The bimodality of the test resolution distribution is the structural motivation for our native-resolution multi-scale
TTA strategy in Section~\ref{sec:methodology}.

\subsection{Implications}

The combination of (a) institutional disjointness between train and test, (b) different ROV generations and camera
systems, and (c) different epochs of data collection makes this an unusually severe distribution-shift task for an
in-domain detection benchmark. Two lessons from this analysis directly shaped our pipeline:

\begin{enumerate}[leftmargin=*]
  \item \textbf{MBARI-pretrained models are exactly the right zero-shot ensemble members} because they were trained on
    MBARI VARS imagery --- precisely the test distribution. We exploit this in Section~\ref{sec:methodology}.
  \item \textbf{Multi-scale TTA must target native test resolutions} (720 or 1920) rather than common defaults (1024, 1280,
    1536) which match no test cluster.
\end{enumerate}


\section{Methodology}\label{sec:methodology}

Our final pipeline produces predictions for each of the 1{,}425 test images via the following steps:

\begin{enumerate}[leftmargin=*]
  \item Train 12 architecturally diverse detectors on a V1 external-augmented training set of 17{,}907 images.
  \item Independently run inference for each of the 12 trained detectors plus 3 MBARI VARS-pretrained zero-shot detectors
    at default resolution \texttt{imgsz=1280}.
  \item Run 6 additional inference passes on the Ultralytics-compatible members at \texttt{imgsz=720} (multi-scale TTA at
    the native resolution of the small-image test cluster).
  \item Pool all 21 prediction CSVs and apply per-class Soft-NMS at $\sigma{=}0.7$.
  \item Output the resulting per-class detection CSV. We do not impose a hard top-$K$ cap on the per-image, per-category
    detection count; the only score-based filter is the Soft-NMS decay threshold $\tau{=}10^{-4}$
    (Equation~\ref{eq:softnms}). Per-class top-100 attribution used in the credit analysis
    (Section~\ref{sec:contribution_analysis}) is an \emph{analysis} cap on the ensemble output, not a submission cap.
\end{enumerate}

\subsection{Training Data: V1 External Mining + Clean Ground Truth}

We split the 6{,}463-image competition train set 85/15 (seed 42) into a 5{,}505-image training split and a 958-image
local-validation split. The training split is augmented with 12{,}408 images mined from FathomNet via the
\verb|fathomnet-py| API, capped at 1{,}000 images per category to avoid head-class flooding (V1 mining,
\verb|src/data/mine_fathomnet.py|). After merging, the combined V1 dataset contains 17{,}907 images and 93{,}645 annotations (we use the post-bugfix variant
\verb|data/yolo_combined_clean_vlm_fixed/|, fixing a 1{,}111-annotation physonect/hydroid mislabeling discovered on
2026-03-15). We additionally include 7{,}059 Grounding DINO (GDINO,~\cite{liu2023gdino}) pseudo-labels (confidence $\geq$ 0.35, box area
$\geq$ 0.7 of image area filtered out) on competition train images to fill PU-missing labels.

The choice to use V1 (and not larger) is empirical: V2 mining via descendant taxa (24{,}632 images), V2b
(31{,}228), and V2c (35{,}521) all monotonically reduced Kaggle scores from 0.2334 to 0.2165, 0.1965, and 0.1882
respectively. We did not isolate the cause; we hypothesize that the descendant-taxa images introduce more domain shift
than they provide labeling benefit, but our experiments do not separate this from added label noise in the mined
annotations --- indeed the two coincide in the clearest case we examined, where V2 ``hydroid'' images were
$\sim$97\% narcomedusae/trachymedusae, i.e.\ off-domain organisms carrying the wrong competition label.

\subsection{15-Member Ensemble Composition}

Table~\ref{tab:ensemble_members} lists all 15 ensemble members with their architectures, training data, and per-class
top-K credit contributions (defined in Section~\ref{sec:contribution_analysis}).


\begin{table}[htbp]
\centering
\caption{Composition of the 15-member ensemble. \textbf{Credits} \% = fraction of per-class top-100 ensemble outputs
attributable to that member (Section~\ref{sec:contribution_analysis}). RT-DETR family (members 1--3) collectively
contributes 65.8\% of credits; MBARI VARS-pretrained zero-shot members (4, 6, 7) contribute 18.5\%. Training-data
abbreviations: ``cp'' = copy-paste augmentation~\cite{ghiasi2021copypaste}; ``test-RFS'' = repeat-factor
sampling (RFS) toward the estimated test-category distribution (Section~\ref{sec:results}).}
\label{tab:ensemble_members}
\renewcommand{\arraystretch}{1.05}
\setlength{\tabcolsep}{4pt}
\small
\begin{tabular}{rlllr}
\toprule
\# & \textbf{Member name} & \textbf{Architecture} & \textbf{Training data} & \textbf{Credits \%} \\
\midrule
1  & RT-DETR (copy-paste)        & RT-DETR-X                  & V1 + cp aug          & \textbf{34.9} \\
2  & RT-DETR (test-aligned)      & RT-DETR-X                  & V1 + test-RFS        & 18.9 \\
3  & RT-DETR (fixed)             & RT-DETR-X                  & V1                   & 12.0 \\
4  & MBARI Benthic ZS            & YOLO11x                    & \textbf{MBARI VARS pretrain (zero-shot)} & 8.8 \\
5  & RF-DETR Large               & DINOv2-ViT-L backbone     & V1                   & 7.4 \\
6  & MBARI 315k ZS               & YOLOv8                     & \textbf{MBARI VARS pretrain (zero-shot)} & 5.5 \\
7  & MBARI Midwater ZS           & YOLO11x                    & \textbf{MBARI VARS pretrain (zero-shot)} & 4.2 \\
8  & DINO ResNet-50              & DINO + R50                 & V1                   & 1.8 \\
9  & RF-DETR Base                & DINOv2-ViT-S backbone     & V1                   & 1.7 \\
10 & DINO Swin-L (cp)            & DINO + Swin-L              & V1 + cp              & 1.1 \\
11 & Florence-2                  & DaViT + seq2seq decoder    & V1 (HF fine-tune)    & 1.0 \\
12 & DDQ Swin-L (fixed)          & DDQ-DETR + Swin-L          & V1                   & 1.0 \\
13 & DINO Swin-L (fixed)         & DINO + Swin-L              & V1                   & 0.7 \\
14 & DDQ Swin-L (cp)             & DDQ-DETR + Swin-L          & V1 + cp              & 0.7 \\
15 & DINO Swin-L v5              & DINO + Swin-L              & V1 + 700 Claude $\times 3$ & 0.6 \\
\bottomrule
\end{tabular}
\end{table}

\paragraph{Architecture family diversity.} The 15 members span six architecture families: RT-DETR (3 variants), RF-DETR (2),
DINO (4), DDQ (2), Florence-2 (1), and YOLO-based MBARI ZS (3). The DETR-family dominance follows from PU robustness:
DETR's set-prediction loss ignores unmatched queries rather than penalizing them as background, mitigating the PU bias that
hurts anchor-based detectors.

\paragraph{Copy-paste augmentation.} Three of the 15 members (RT-DETR, DINO Swin-L~\cite{liu2021swin}, DDQ Swin-L) use copy-paste augmentation
\cite{ghiasi2021copypaste} at training time, where rare-class crops are pasted onto host images. Each cp-variant added
+0.0005 to +0.0048 in our ensemble; the gain is consistent but small.

\paragraph{MBARI VARS pretrained zero-shot members.} The three MBARI zero-shot members (Benthic supercategory YOLO11x, Midwater
supercategory YOLO11x, 315k species YOLOv8) are sourced from FathomNet's HuggingFace release \cite{fathomnet_hf2025}.
We use them \emph{zero-shot} --- no fine-tuning on V1 or competition data --- with category mapping at output time via
hand-curated dictionaries. Table~\ref{tab:mbari_mapping} reports exact coverage statistics and examples of ambiguous
mappings. Section~\ref{sec:negative_results} reports our finding that fine-tuning these checkpoints on V1 is
\emph{actively harmful} ($-0.025$ Kaggle).


\begin{table}[htbp]
\centering
\caption{Category mapping coverage from MBARI VARS pretrained model outputs to FathomNetCLEF 2026's 32 competition
categories. \textbf{Coverage} is the fraction of source classes that map cleanly to a competition category (remainder are
dropped at inference time). Mappings are hand-curated and intentionally conservative. Full per-target distribution of the
315k species mapping is in Appendix~A; the 29-supercategory Benthic mapping and 22-supercategory
Midwater mapping fit inline in the inference source code.}
\label{tab:mbari_mapping}
\renewcommand{\arraystretch}{1.05}
\setlength{\tabcolsep}{5pt}
\small
\begin{tabular}{llll}
\toprule
\textbf{Model} & \textbf{Source classes} & \textbf{Coverage} & \textbf{Mapping file} \\
\midrule
MBARI Benthic   & 29 supercategories         & 21/29 ($\sim$72\%)         & inlined Python dict (Benthic inf.\ script) \\
MBARI Midwater  & 22 supercategories         & 14/22 ($\sim$64\%)         & inlined \texttt{OLD\_MIDWATER\_MAP} dict \\
MBARI 315k      & 4{,}218 species            & 3{,}212/4{,}218 (76.1\%)   & \texttt{data/\allowbreak concept\_to\_category.json} \\
\bottomrule
\end{tabular}

\smallskip
\textbf{Ambiguous mapping examples.}
``Stalked crinoid'' (Benthic) sometimes mismatches feather star at uncommon angles.
``Stony coral'' and ``Sea fan'' (Benthic) compete for the same crops at certain camera angles where colony morphology is
ambiguous.
``Calycophoran siphonophore nectosome'' and ``Physonect siphonophore nectosome'' (Midwater) both fold into our broader
siphonophore categories; ``Bathochordaeus outer/inner filter'' map to larvacean (the larvacean's filter house).
For 315k, many fish species (969 distinct concepts) collapse to ``bony fish'', losing species-level resolution.
Unmapped 315k entries (1{,}006/4{,}218 = 23.9\%) include non-organism concepts (e.g., ``1-gallon paint bucket'',
``2G Robotics structured light laser'') and out-of-scope taxa.

\textbf{Implication.} Despite the lossy mappings, the three MBARI ZS members collectively contribute 18.5\% of per-class
top-K ensemble credits (Table~\ref{tab:ensemble_members}). The MBARI Benthic ZS \emph{uniquely} provides detection signal
for soft coral (no other ensemble member detects any soft coral on the proxy); sea fan, bivalve, and crab are also
dominated by Benthic ZS. 315k ZS wins sea cucumber and shrimp. These orthogonal contributions justify keeping all three
MBARI ZS members even when proxy-F1 metrics rank them below DETR-family members.
\end{table}

\paragraph{Auditing whether conservative mapping introduces systematic false positives.} A natural concern with the
many-species-to-one-category mapping is that visually adjacent target categories (e.g., \emph{sea fan} vs.\ \emph{stony
coral}, \emph{soft coral} vs.\ \emph{black coral}) could absorb spurious detections from the wrong source species and
inflate per-class false positives. Two pieces of evidence argue against this in our data. First, the per-class F1 winner
breakdown (Table~\ref{tab:per_class_winners}) shows that MBARI Benthic ZS \emph{uniquely} detects soft coral (the only
model with nonzero F1 on this category) and dominates sea fan ($F_1 = 0.115$, the strongest model-category cell anywhere
in our matrix), while stony coral and barnacle score zero \emph{across all 15 models in the pool} --- i.e., the failure
mode for these latter categories is uniform across all members, not specific to MBARI. Second, the categories where MBARI
ZS wins (soft coral, sea fan, crab, bivalve, sea cucumber, shrimp, feather star) are not adjacent in feature space to
high-confusion target categories (e.g., MBARI Benthic is not the top contributor to sea pen, hydroid, or black coral, all
plausible confusion partners for sea fan/soft coral). A more rigorous per-class precision/recall decomposition of MBARI
predictions, ideally on a fully-labeled held-out subset of the test distribution, would be a stronger audit; we did not
have access to such a labeled subset and we explicitly note this as a limitation. We list per-class P/R decomposition for
the MBARI mapping as a candidate follow-up in Section~\ref{sec:future_work}.

\paragraph{Training compute and per-architecture details.} Table~\ref{tab:training_details} lists per-architecture training
schedules, batch sizes, learning rates, augmentation strategies, and compute budgets. The total training budget across the
12 trained members was approximately 170 GPU-hours on H200 hardware.


\begin{table}[htbp]
\centering
\caption{Training details per architecture family. All members trained on the V1 combined fixed dataset (17{,}907 images)
except MBARI ZS members, which were not trained. Compute budget detailed below the table.}
\label{tab:training_details}
\renewcommand{\arraystretch}{1.05}
\setlength{\tabcolsep}{3pt}
\footnotesize
\begin{tabular}{lllrrll}
\toprule
\textbf{Family} & \textbf{Framework} & \textbf{Config} & \textbf{Ep.} & \textbf{bsz} & \textbf{lr0} & \textbf{Augmentation} \\
\midrule
RT-DETR ($\times 3$)   & Ultralytics     & rtdetr\_baseline    & 10  & 16 & $10^{-4}$         & mosaic, h-flip, $\pm$cp \\
DINO-SwinL ($\times 3$) & MMDet 3.x       & dino\_swinl\_*      & 11--12 & 8  & $10^{-4}$         & RCResize, h-flip, $\pm$cp \\
DINO-R50               & MMDet 3.x       & dino\_r50\_*        & 10  & 8  & $10^{-4}$         & RCResize, h-flip \\
DDQ-SwinL ($\times 2$) & MMDet 3.x       & ddq\_swinl\_*       & 9--12 & 8  & $10^{-4}$         & RCResize, $\pm$cp \\
RF-DETR Large          & HuggingFace Transformers & rfdetr\_large       & 14  & 8  & $5{\cdot}10^{-5}$ & DINOv2 default \\
RF-DETR Base           & HuggingFace Transformers & rfdetr\_base        & 15  & 16 & $5{\cdot}10^{-5}$ & DINOv2 default \\
Florence-2             & HuggingFace Transformers & full FT, frozen vis & 5   & 4  & $10^{-5}$         & none (autoregressive) \\
MBARI Benthic/Mid/315k ZS & ---          & no training         & --- & ---& ---               & --- \\
\bottomrule
\end{tabular}

\smallskip
\textbf{Training compute (per member, single H200 unless noted):} RT-DETR family $\sim$6--8 GPU-h each; DINO-SwinL family
$\sim$18--22 GPU-h each (via PyTorch Distributed Data Parallel, DDP, across 4 H200 with the NVIDIA Collective Communications Library (NCCL) NVLink-SHARP (NVLS)
transport disabled as a workaround); DDQ-SwinL family $\sim$14--16 GPU-h each;
RF-DETR Large $\sim$10 GPU-h; RF-DETR Base $\sim$5 GPU-h; Florence-2 full fine-tune $\sim$20 GPU-h. Total training
budget across the 12 trained members: $\approx$170 GPU-hours.

\textbf{Inference budget per member (1{,}425 test images at \texttt{imgsz=1280}):} Ultralytics 5--8 min; MMDet 8--12 min;
HuggingFace Transformers 3--5 min; Florence-2 generative inference 12--15 min (slowest due to autoregressive decoding). Multi-scale
TTA at \texttt{imgsz=720} is faster: 2--3 min per Ultralytics member.

\textbf{Soft-NMS ensembling:} GPU-accelerated via \texttt{torchvision.ops.box\_iou}; build time scales superlinearly with
input count: 15 inputs $\sim$10 min, 21 inputs $\sim$25 min, 27 inputs $\sim$45 min, 39 inputs $\sim$25 min (varies with
contention).
\end{table}

\paragraph{Use of test data during development.} The 700-image Claude-annotated proxy
(Section~\ref{sec:annotation_protocol}) was used \emph{only} as an offline F1 ranking signal between submissions; it
proved empirically unreliable (Section~\ref{sec:negative_results}) and did not drive our final picks. Separately, four
models were trained on V1 \emph{plus} these self-labeled test images (upsampled 3$\times$): three MBARI fine-tuned
variants that appear only as negative results (Section~\ref{sec:negative_results}), and DINO Swin-L v5 (exp073, member 15
in Table~\ref{tab:ensemble_members}) --- the single such model in a final pick. We report both the 15-model number
(0.3035) and a 14-model variant omitting exp073 (0.3031); Section~\ref{sec:compliance} and Table~\ref{tab:testdata_use}
give the full rule-compliance audit.

\subsection{Test-Image Annotation Protocol}\label{sec:annotation_protocol}

For reproducibility we describe exactly how the 700-image proxy was produced; the full script
(\texttt{scripts/preannotate\_coco.py}) is in our code release. Each test image was sent in a single vision API call to a
Claude Opus model (the exact model identifier and all hyperparameters are pinned in the released script). The system
prompt enumerates all 32 categories, each with a one-line visual descriptor written to disambiguate confusable pairs
(brittle star vs.\ sea star, sea fan vs.\ soft coral, sea slug vs.\ sea snail, calycophoran vs.\ physonect
siphonophore). The prompt is preceded by 32 exemplar reference images --- one confirmed instance per category, each with
a green ground-truth box and label --- which are prompt-cached so the preamble is paid once across the batch. The model
is instructed to detect \emph{every} visible organism and to emit low-confidence candidates rather than skip them
(favoring recall, since outputs were intended for manual review).

Output is constrained to a typed schema (a \texttt{pydantic} model): a list of instances, each with a
\texttt{category\_name} (validated against the 32 names), a normalized \texttt{[x, y, w, h]} box with $(x,y)$ the
top-left corner, and a \texttt{confidence} label in $\{\text{high}, \text{medium}, \text{low}\}$. Each instance is
converted to a COCO annotation: boxes are clamped to the image bounds, sub-pixel boxes are dropped, and instances whose
name does not match the taxonomy are logged and discarded. The run yielded a 5{,}907-annotation COCO proxy over the 700
images. This proxy was used as an offline F1 ranking signal (found unreliable, Section~\ref{sec:negative_results}) and,
for one final-pick member only (\texttt{exp073}), as additional training data; the full accounting is in
Table~\ref{tab:testdata_use}.

\subsection{Multi-Scale Test-Time Augmentation at Native Resolutions}

Our key methodological contribution is a TTA strategy targeted at the test set's bimodal native resolution distribution
(Section~\ref{sec:dataset}). After observing that 14.6\% of test images have longest dimension $\leq$720 (mostly 720$\times$486)
and 84.7\% have longest dimension 1537--1920, we hypothesized that inference at standard
\texttt{imgsz=1280} forces $1.78\times$ upscaling for the small cluster (smearing organism edges) and $1.5\times$
downscaling for the large cluster (mostly information-preserving).

We added 6 additional inference passes at \texttt{imgsz=720} for the 6 Ultralytics-compatible members (RT-DETR cp / ta /
fixed and the 3 MBARI ZS), pooling all 21 prediction streams (15 base $+$ 6 TTA720) into a single Soft-NMS ensemble.
This raised public Kaggle from 0.2996 to \textbf{0.3035} ($+0.0039$). We attempt to attribute this gain to each
resolution bucket in Table~\ref{tab:per_bucket_tta}; the proxy F1 measurement fails to register the Kaggle gain, providing
additional empirical evidence that the proxy is unreliable for fine-grained ensemble ranking.


\begin{table}[htbp]
\centering
\caption{TTA effect by test-resolution bucket, including a non-native-scale (TTA@1536) comparison. The 700-image
Claude proxy is partitioned by the longest dimension of each underlying test image. ``Small'' = $\leq$720 pixels
(102 proxy images, $\sim$14.6\% of test set); ``Large'' = 1537--1920 pixels (595 proxy images, $\sim$84.7\% of test
set); 3 proxy images fall in the ``Middle'' bucket and are omitted from per-bucket display. Per-bucket
multi-IoU-averaged F1 over IoU thresholds $\{0.3, 0.5, 0.7\}$ at conf$\geq$0.1 is reported, computed from
\texttt{src/evaluation/score\_proxy\_f1\_per\_bucket.py}. \textbf{The proxy fails to detect the +0.0039 public-Kaggle
gain from TTA@720 in either bucket, and incorrectly ranks the Kaggle-regressive TTA@1536 ensemble above the
Kaggle-winning TTA@720 ensemble.} This is direct empirical evidence that the Claude proxy is unreliable for
fine-grained ensemble ranking in PU detection, supporting our broader recommendation to use small-image proxies only
for catastrophic-regression sanity checks. We did not run a fresh TTA@1920 ensemble during the sprint window;
TTA@1536 is the closest non-native-large-scale ensemble available and is sufficient to test the qualitative claim.}
\label{tab:per_bucket_tta}
\renewcommand{\arraystretch}{1.05}
\setlength{\tabcolsep}{4pt}
\footnotesize
\begin{tabular}{lcccc}
\toprule
\textbf{Submission} & \textbf{Small} & \textbf{Large} & \textbf{Combined} & \textbf{Public Kaggle} \\
& (102 imgs) & (595 imgs) & (700 imgs) & (1{,}425 imgs) \\
\midrule
15-model winner (no TTA)           & 0.0103 & 0.0142 & 0.0138 & 0.2996 \\
+ TTA@720 (native-small)           & 0.0087 & 0.0127 & 0.0123 & \textbf{0.3035} \\
+ TTA@1536 (non-native)            & 0.0098 & 0.0132 & 0.0128 & 0.2961 \\
\midrule
$\Delta$ TTA@720 $-$ baseline      & \minus{0.0016} & \minus{0.0015} & \minus{0.0015} & \plus{0.0039} \\
$\Delta$ TTA@1536 $-$ baseline     & \minus{0.0005} & \minus{0.0010} & \minus{0.0010} & \minus{0.0035} \\
\bottomrule
\end{tabular}

\smallskip
\textbf{Interpretation.} The two $\Delta$ rows expose the inversion. On Kaggle, TTA@720 is the only positive lever; TTA@1536
is regressive ($-0.0035$). On the proxy, the ordering is reversed: TTA@1536 looks marginally better than TTA@720, and both
look worse than baseline. We attribute the proxy/Kaggle inversion to a combination of (i) systematic Claude
mis-annotation in the long-tail categories where most TTA gain accrues, (ii) IoU-averaged F1 being a poor surrogate for
mAP@[.5:.95] at low per-image $N$, and (iii) per-class top-K re-ranking effects not measured by bucket-level F1.
Empirically, the proxy correctly flags catastrophic regressions ($\geq$0.01 absolute) but cannot rank ensembles in
the regime separating our top-five Kaggle picks. We acknowledge this limitation in Section~\ref{sec:limitations}.
\end{table}

We do \emph{not} include TTA at intermediate scales (1024, 1280, 1536) because none natively match a test cluster, and our
empirical experiments confirm they hurt (Section~\ref{sec:negative_results}). We also do not include TTA at 1920 in the
final pipeline because adding 1920 on top of 720 yielded only $-0.0002$ Kaggle (Section~\ref{sec:negative_results}); we
hypothesize that the 1280-default inference already captures most of the information that 1920 inference would provide,
since 1280 is a $1.5\times$ downsample of native 1920$\times$1080.

\subsection{Soft-NMS Ensembling at $\sigma{=}0.7$}

For each category $c$, we sort all $(\text{image}, c)$ prediction triplets by score descending. For each top-scoring
box $b_i$, we decay all overlapping boxes' scores via the Soft-NMS Gaussian decay
\begin{equation}
\hat{s}(b_j) \;=\; s(b_j) \cdot \exp\!\left( - \frac{ \mathrm{IoU}(b_i, b_j)^2 }{ \sigma } \right) \quad \forall j \neq i.
\label{eq:softnms}
\end{equation}
Boxes whose decayed score drops below threshold $\tau{=}10^{-4}$ are removed. We note that
Equation~\eqref{eq:softnms} reproduces the original Bodla \emph{et al.}~\cite{bodla2017softnms} formulation
(non-normalized denominator $\sigma$); some later implementations adopt a normalized variant
$\exp(-\mathrm{IoU}^2 / 2\sigma^2)$. Our $\sigma$ sweep values map to the original convention; readers
comparing against the normalized form should rescale by a factor of $\sqrt{2}$ ($\sigma{=}0.7$ here corresponds
to $\sigma'{\approx}0.59$ under the normalized convention).

\paragraph{No per-member calibration.} We pool predictions from heterogeneous detectors at their raw output scores, without
any per-member calibration (Platt scaling~\cite{platt1999calibration}, temperature scaling~\cite{guo2017calibration},
isotonic regression, or per-architecture conf-thresholding).
The Kaggle mAP@[.5:.95] metric is rank-based per category, so absolute score calibration does not affect the metric
directly. Cross-member calibration could however change which member \emph{wins} the score competition in the Soft-NMS
decay step, and may interact with the standalone-F1 anti-correlation observation in Section~\ref{sec:results}. We did not
benchmark calibration-aware ensembling; we list it as future work in Section~\ref{sec:future_work}.

The optimal $\sigma$ migrated during the sprint: $\sigma{=}1.0$ was best in the 10-model era, $\sigma{=}0.7$ became
optimal at 15 models. We swept $\sigma \in \{0.7, 0.8, 1.0\}$ on the final 21-input ensemble (Table~\ref{tab:sigma_sweep}); 0.7 is the local optimum
within $\pm 0.001$. We did not evaluate $\sigma < 0.7$ before the deadline; the monotone falloff above 0.7 makes a lower
optimum unlikely but we did not confirm it.

\begin{table}[htbp]
\centering
\caption{Soft-NMS $\sigma$ sweep on the 21-input ensemble (15 base + 6 TTA720). $\sigma{=}0.7$ is the optimum.}
\label{tab:sigma_sweep}
\small
\begin{tabular}{ccc}
\toprule
\textbf{$\sigma$} & \textbf{Public Kaggle mAP} & \textbf{$\Delta$ vs $\sigma{=}0.7$} \\
\midrule
\textbf{0.7} & \textbf{0.3035} & --- \\
0.8 & 0.3025 & \minus{0.0010} \\
1.0 & 0.3024 & \minus{0.0011} \\
\bottomrule
\end{tabular}
\end{table}

\subsection{Per-Class Top-K Member Contribution Analysis}\label{sec:contribution_analysis}

For each per-class top-100 row in the final ensemble output, we attribute it to the member CSV that produced it by matching
on \texttt{(image\_id, category\_id)} with $\mathrm{IoU} \geq 0.7$ and minimum score difference. The member that
contributes a row to the final top-K wins one ``credit''. Table~\ref{tab:ensemble_members} reports the resulting
credit percentages, which are used in the discussion of standalone-F1 anti-correlation in Section~\ref{sec:results}.

\section{Results}\label{sec:results}

\subsection{Final Leaderboard}

Our pipeline ranks second of 102 teams on \emph{both} the public and the final private leaderboard. The public
leaderboard (${\approx}48\%$ of the test set) scores our best submission at mAP \textbf{0.3035}; the private leaderboard
(the remaining ${\approx}52\%$, now released and reflecting the official final standings) scores it at \textbf{0.2964}.
Our position was stable across the split: we held second on the private leaderboard, trailing the first-place team (HSU
Lab, 0.3042) by 0.0078 and leading third (0.2962) by 0.0002, and our public$\to$private drop ($-0.0071$) was smaller
than the leader's ($-0.0168$) --- evidence that our public-leaderboard-guided design choices
(Section~\ref{sec:limitations}) did not overfit the public split. Table~\ref{tab:final_results} lists all reported
submissions by leaderboard split, including the 14-model transparency variant (0.3031 public) --- which drops the one
final-pick member trained on Claude-relabeled test images --- audited in Section~\ref{sec:compliance}.

\begin{table}[htbp]
\centering
\caption{Reported scores on the \emph{public} Kaggle leaderboard (team \textbf{FAU CAAI}, 2nd of 102 at competition
close); metric is mAP@[.50:.95] throughout. On the private leaderboard (the official final ranking, now released) our
best submission scores 0.2964, also 2nd of 102; per-slot private scores are available in our Kaggle submission history.
``Final pick'' rows were among our five selections locked at the deadline (2026-05-08); the ``late'' row is a
post-deadline late submission --- visible in our Kaggle submission history but not eligible for official ranking.}
\label{tab:final_results}
\renewcommand{\arraystretch}{1.05}
\setlength{\tabcolsep}{5pt}
\small
\begin{tabular}{lccc}
\toprule
\textbf{Submission} & \textbf{Public mAP} & \textbf{Phase} & \textbf{Evaluation status} \\
\midrule
15-model + TTA720 ($\sigma{=}0.7$) --- slot 1      & \textbf{0.3035} & final pick & public split \\
15-model triple-scale, ULT (27 streams) --- slot 2 & 0.3033          & final pick & public split \\
15-model triple-scale, full (39 streams) --- slot 3 & 0.3020         & final pick & public split \\
15-model, no TTA --- slot 4                          & 0.2996         & final pick & public split \\
Lean-10 base, no TTA --- slot 5                      & 0.2983         & final pick & public split \\
\midrule
14-model + TTA720 (omits \texttt{exp073})           & 0.3031         & post-deadline late & not eligible \\
\bottomrule
\end{tabular}
\end{table}

\subsection{Cumulative Ablation}

Table~\ref{tab:ablation} reports the incremental Kaggle improvement at each major modification of our pipeline.
The cumulative improvement from baseline is $+0.230$ Kaggle.


\begin{table}[htbp]
\centering
\caption{Cumulative ablation. Each row introduces one modification on top of the prior pipeline; $\Delta$ is its
incremental public-Kaggle improvement. Final row corresponds to the locked-in submission for slot 1 of our 5
final-submission picks.}
\label{tab:ablation}
\renewcommand{\arraystretch}{1.06}
\setlength{\tabcolsep}{4pt}
\footnotesize
\begin{tabular}{rp{0.55\columnwidth}rrr}
\toprule
\# & \textbf{Modification} & \textbf{Kaggle} & \textbf{$\Delta$} & \textbf{Cumulative} \\
\midrule
0  & RT-DETR-X on 5{,}505 competition train images only (epoch 10)                       & 0.0731            & ---              & ---     \\
1  & + V1 external mining (12{,}408 supplementary FathomNet images)                      & \textbf{0.2256}   & \plus{0.1525}    & +0.1525 \\
2  & Switch to 5-arch ensemble (RT-DETR + DINO-SwinL + DINO-R50 + RF-DETR + DDQ)          & 0.2531            & \plus{0.0275}    & +0.180  \\
3  & + Florence-2 (DaViT + seq2seq) $\to$ 6-model                                         & 0.2583            & \plus{0.0052}    & +0.185  \\
4  & + Copy-paste RT-DETR / DINO-SwinL / DDQ-SwinL $\to$ 9-model                          & 0.2638            & \plus{0.0055}    & +0.191  \\
5  & + Test-distribution-aligned RT-DETR (repeat-factor sampling) $\to$ 11-model           & 0.2657            & \plus{0.0019}    & +0.193  \\
6  & + DINO-SwinL v5 (V1 + 700 Claude-annotated test imgs $\times 3$) $\to$ 12-model      & 0.2678            & \plus{0.0021}    & +0.195  \\
7  & + MBARI Benthic ZS pretrained (zero-shot) $\to$ 13-model                             & 0.2894            & \plus{0.0216}    & +0.216  \\
8  & + MBARI Midwater ZS $\to$ 14-model                                                   & 0.2888            & \minus{0.0006}   & +0.216  \\
9  & + MBARI 315k ZS $\to$ 15-model                                                       & \textbf{0.2996}   & \plus{0.0108}    & +0.227  \\
10 & Tune Soft-NMS $\sigma$ to 0.7 (search over 0.7/0.8/1.0)                      & 0.2996            & 0                & +0.227  \\
11 & \textbf{+ multi-scale TTA at \texttt{imgsz=720} (6 Ultralytics members)}             & \textbf{0.3035}   & \plus{0.0039}    & \textbf{+0.230} \\
\multicolumn{5}{l}{\textit{Transparency variant (Section~\ref{sec:compliance}, post-deadline late submission):}} \\
12 & 14-model + TTA720 omitting DINO Swin-L v5 (the test-self-labeled member)             & 0.3031            & \minus{0.0004}   & +0.230  \\
\bottomrule
\end{tabular}
\end{table}

The three largest single jumps are (i) V1 external data mining ($+0.153$), (ii) addition of three MBARI VARS-pretrained
zero-shot members ($+0.032$ aggregate over rows~7--9), and (iii) multi-scale TTA at \texttt{imgsz=720} ($+0.004$). The
copy-paste augmentation, test-distribution-aligned sampling, and Florence-2 contributions are individually small
($\leq +0.005$) but cumulatively meaningful.

\paragraph{How the ``test-distribution-aligned'' repeat-factor sampling (RFS)~\cite{gupta2019lvis} target was estimated (ablation row 5).} Since the
test set is unlabeled, we cannot use the true test-category distribution. We instead estimated it from the predictions
of our best single in-domain model at the time: we ran DINO Swin-L copy-paste at conf$\geq$0.3 on the 1{,}425 unlabeled
test images and tallied per-category detection counts. The per-class repeat factor is then
$w_c = \mathrm{clip}\!\left(\hat{p}^{\mathrm{test}}_c / p^{\mathrm{train}}_c,\, 0.2,\, 5.0\right)$ followed by
mean-normalization across the 32 categories ($\hat{p}^{\mathrm{test}}_c$ from the conf-thresholded predictions,
$p^{\mathrm{train}}_c$ from V1+competition train annotation frequencies). Resulting key weights: isopod $4.9\times$,
sea cucumber $2.3\times$, sponge $1.9\times$, crab $1.9\times$; sea fan $0.25\times$, barnacle $0.25\times$, stony coral
$0.28\times$ (full weights in \texttt{configs/test\_aligned\_weights.json}). This is a chicken-and-egg estimate: the
better the single model, the better the target, but the target is then used to train an even better model. The actual
ablation gain is small ($+0.0019$ from row~5), indicating either a high-quality estimate or a low-sensitivity loss
landscape; we cannot distinguish the two from this single experiment.

\subsection{Ensemble Pruning by Standalone F1 Fails: A Standalone-F1/Contribution Anti-Correlation}\label{sec:anticorr}

\begin{figure}[htbp]
\centering
\begin{tikzpicture}
\begin{axis}[
    width=0.95\columnwidth,
    height=4.6cm,
    xlabel={Standalone proxy F1 (700-image Claude proxy, multi-IoU avg)},
    ylabel={\% of per-class top-K credits},
    xmin=0.005, xmax=0.040,
    ymin=0,    ymax=40,
    grid=both,
    grid style={line width=.1pt, draw=gray!30},
    title={\small \textbf{Standalone F1 is anti-correlated with ensemble contribution}},
    legend pos=north east,
    legend cell align=left,
    legend style={font=\scriptsize},
]
\addplot[
    only marks,
    mark=*, mark size=4pt,
    color=red!80!black,
] coordinates {
    (0.0230, 34.9)   
    (0.0186, 18.9)   
    (0.0190, 12.0)   
};
\addlegendentry{RT-DETR family}

\addplot[
    only marks,
    mark=square*, mark size=4pt,
    color=teal!80!black,
] coordinates {
    (0.0182, 8.8)    
    (0.0235, 5.5)    
    (0.0061, 4.2)    
};
\addlegendentry{MBARI ZS family}

\addplot[
    only marks,
    mark=triangle*, mark size=4pt,
    color=purple!70!black,
] coordinates {
    (0.0202, 7.4)    
    (0.0308, 1.7)    
};
\addlegendentry{RF-DETR family}

\addplot[
    only marks,
    mark=diamond*, mark size=4pt,
    color=blue!70!black,
] coordinates {
    (0.0233, 1.8)    
    (0.0200, 1.1)    
    (0.0318, 1.0)    
    (0.0280, 0.7)    
    (0.0294, 0.7)    
    (0.0357, 0.6)    
};
\addlegendentry{DINO/DDQ family}

\addplot[
    only marks,
    mark=star, mark size=4pt,
    color=orange!80!black,
] coordinates {
    (0.0237, 1.0)    
};
\addlegendentry{Florence-2}

\node[font=\scriptsize, anchor=west] at (axis cs:0.024, 36) {RT-DETR (cp): 34.9\% credits at $F_1{=}0.023$};
\node[font=\scriptsize, anchor=south west] at (axis cs:0.0357, 1.5) {\makecell[l]{DINO Swin-L v5\\$F_1{=}0.036$, 0.6\%}};

\end{axis}
\end{tikzpicture}
\caption{Per-member ensemble contribution credits versus standalone proxy F1. The relationship is \textbf{negative}: the
highest-F1 single model (DINO Swin-L v5) contributes only 0.6\% of top-K credits while the three RT-DETR variants
($F_1 \in [0.019, 0.023]$) contribute 65.8\% combined (Spearman $\rho{=}-0.74$, $p{=}0.0017$). Standalone metrics
misrank ensemble members in PU detection.}
\label{fig:credits_vs_f1}
\end{figure}
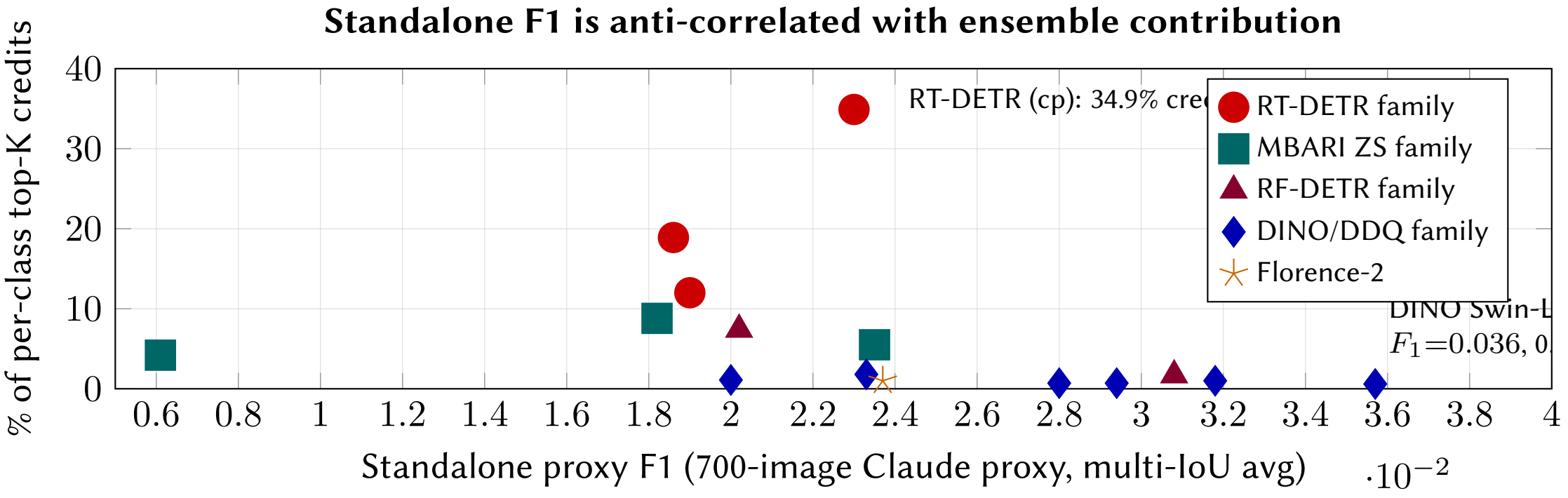

Figure~\ref{fig:credits_vs_f1} plots each ensemble member's \% of top-K credits against its standalone proxy F1. In our
data, the relationship is \emph{negative}: the highest-F1 single model (DINO Swin-L v5, $F_1 = 0.0357$) contributes only
0.6\% of top-K credits, while the three RT-DETR variants ($F_1 \in [0.019, 0.023]$) contribute 65.8\% combined. Computing
the rank correlation across all 15 ensemble members yields Spearman $\rho = -0.74$, 95\% bootstrap CI
$[-0.92, -0.35]$ from $10{,}000$ resamples, $p = 0.0017$; the corresponding Pearson $r = -0.28$ ($p = 0.30$) is much
weaker, suggesting the underlying relationship is monotonic in rank rather than linear in raw F1. We frame this as a
\emph{hypothesis} suggested by our data rather than an established conclusion, because (a) the proxy F1 used to
rank single models is empirically unreliable (Section~\ref{sec:negative_results}), (b) we have not validated the
relationship on a separate dataset, and (c) the $n=15$ sample size --- while sufficient for the rank test to reach
statistical significance --- is small.


We hypothesize this arises because RT-DETR is a high-recall detector with relatively low per-box precision: it produces
many candidate boxes, of which the highest-scoring ones survive Soft-NMS top-K. Higher-precision low-recall models
(DINO Swin-L v5, Florence-2) produce few candidates that mostly fail to win the score competition under Soft-NMS.

\paragraph{Practical implication for ensemble pruning.} If the relationship above holds, standalone metrics may misrank
ensemble members in PU detection. An F1-guided prune (distinct from the credit-ranked Lean-10 of
Table~\ref{tab:deployment}) that dropped the bottom three members by proxy F1 lost 33\% of total credits and Kaggle
dropped by $-0.0026$ (Section~\ref{sec:negative_results}). We treat this as one data point supporting the broader
hypothesis, not as a definitive result.

\paragraph{Sensitivity of the credit-attribution procedure to IoU matching threshold.} The per-class top-K member credit
analysis (Section~\ref{sec:contribution_analysis}) requires choosing an IoU threshold for matching an ensemble row to its
member source. We use IoU $\geq 0.7$ in the main results. To check that the ranking is not an artifact of this specific
threshold, we re-ran the attribution at IoU $\in \{0.6, 0.7, 0.75\}$. Each
member's credit \% varies by at most $\pm 0.1$pp across these thresholds, and the ranking is preserved exactly. The
``standalone-F1 anti-correlated with credits'' observation is therefore robust to this hyperparameter.

\subsection{Per-Class F1 Matrix}

We score each of the 15 single-model standalone outputs against the 700-image Claude proxy (unreliable,
Section~\ref{sec:negative_results}); even so, the per-(model, category) matrix reveals which models ``own'' which
categories.


\begin{table}[htbp]
\centering
\caption{Per-class F1 winners on the 700-image Claude proxy (abridged --- 10 of the 23 categories with nonzero F1; the
full per-(model, category) matrix is in the code repository). Six categories --- sea snail, stony coral, barnacle,
isopod, amphipod, sea slug --- are all-zero across all 15 models. $n_{\mathrm{GT}}$ is the number of proxy ground-truth
boxes. Model-category specialization is striking: MBARI Benthic ZS uniquely detects soft coral and dominates sea fan;
Florence-2 dominates octopus.}
\label{tab:per_class_winners}
\renewcommand{\arraystretch}{1.05}
\setlength{\tabcolsep}{4pt}
\small
\begin{tabular}{rlrll}
\toprule
ID & Category & $n_{\mathrm{GT}}$ & Winning model & Winning $F_1$ \\
\midrule
37 & sponge                       & 879 & DINO ResNet-50          & 0.069 \\
7  & bony fish                    & 458 & DINO Swin-L v5          & 0.065 \\
33 & sea star                     & 348 & DINO Swin-L (cp)        & 0.056 \\
36 & soft coral                   & 292 & \textbf{MBARI Benthic ZS} & 0.021 (only model with signal) \\
41 & urchin                       & 212 & DINO Swin-L (cp)        & 0.039 \\
11 & crab                         & 198 & MBARI Benthic ZS        & 0.043 \\
27 & sea fan                      & 121 & \textbf{MBARI Benthic ZS} & \textbf{0.115} \\
22 & octopus                      &  12 & \textbf{Florence-2}     & \textbf{0.148} \\
19 & jelly                        &  11 & DINO Swin-L v5          & 0.190 \\
24 & physonect siphonophore       &   2 & DINO Swin-L (fixed)     & 0.267 \\
\bottomrule
\end{tabular}
\end{table}

Six categories are all-zero across every model (sea snail, stony coral, barnacle, isopod, amphipod, sea slug); we
hypothesize this is a labeling-physics floor (long-tail classes carrying $\leq 100$ annotations) rather than a
model-capacity issue.

\subsection{Robustness of Reported Deltas to Seed Variance}\label{sec:multi_seed}

A natural concern about single-run ablations is whether the reported $\pm 0.002$--$0.005$ Kaggle deltas exceed
seed-to-seed variance. We measured this on the top-contributing architecture (RT-DETR copy-paste, 34.9\% of per-class
top-K ensemble credits, Section~\ref{sec:contribution_analysis}) by retraining with two additional seeds (123, 456) as
Kaggle post-deadline late submissions. Standalone Kaggle was $0.2419 / 0.2421 / 0.2411$ (mean $0.2417$, std
$\pm 0.0004$) while best local-val mAP@[.5:.95] on the 958-image V1 split was $0.345 / 0.332 / 0.351$ (std $0.008$) ---
Kaggle seed variance $\sim$20$\times$ smaller. We read this as the PU-overfitting / local-val inversion effect in
reverse: local val shares the training data's FathomNet-broader PU distribution, so early-stopping and batch-order noise
are amplified, while the MBARI VARS test set averages them out. All ablation deltas reported in this paper exceed the
$\pm 0.0004$ seed-variance band; a full 12-member sweep ($\sim$150 GPU-hours) would establish this more rigorously
(Section~\ref{sec:future_work}).

\section{Discussion: Negative Results}\label{sec:negative_results}

We report a representative sample of negative results from the 5-week sprint; a complete list is in our supplementary
materials and project memory~\cite{project_repo}. A recurring theme unifies most of them: \emph{any procedure that
derives new training signal from models already fit to the PU / distribution-shifted data amplifies their shared biases
rather than correcting them.} Cross-architecture label completion on PU train regions ($0.167$ vs.\ $0.234$ standalone),
single-family self-training ($0.216$ vs.\ $0.232$), and mean-teacher SFDA (Section~\ref{sec:sfda_experiment}, $-0.028$
standalone) are three instances of this one failure mode; in each, ``agreement'' or ``self-distillation'' is a proxy for
\emph{systematic}, correlated error rather than truth. The only interventions that broke the pattern injected a genuinely
\emph{independent} signal --- external V1 data and MBARI VARS in-distribution pretraining (Section~\ref{sec:results}). We
group the negative results below by the mechanism that defeats each one.

\subsection{Deriving Training Signal from PU/Shifted Models Amplifies Shared Bias}

Each intervention here reuses a model already fit to the PU or distribution-shifted data to manufacture new training
signal, and each amplifies that model's correlated errors rather than correcting them.
\begin{itemize}[leftmargin=*, itemsep=2pt]
  \item \textbf{Cross-architecture label completion} (4-model agreement labels for unlabeled PU train regions): standalone
    Kaggle $0.167$ vs.\ $0.234$ baseline --- agreement among detectors trained on the same PU data confirms shared false
    positives, not truth.
  \item \textbf{Single-family self-training} (RT-DETR pseudo-labels for the next RT-DETR): $0.216$ vs.\ $0.232$.
  \item \textbf{V2/V3 external mining} (descendant taxa): monotonic regression $0.2334 \to 0.2165 \to 0.1965 \to 0.1882$
    as more off-domain images are added.
  \item \textbf{Fine-tuning MBARI ZS checkpoints on V1 + self-labeled test} ($-0.025$): Benthic FT reached $0.393$ local
    val (our best-ever local number) but only $0.2646$ Kaggle in the 14-model ensemble, versus $0.2894$ for the zero-shot
    Benthic (13-model); Midwater and 315k FT behaved identically (local val $0.371$, $0.369$). This is the sprint's
    cleanest Local-Val/Kaggle inversion --- fine-tuning on the FathomNet-broader V1 distribution improves the
    same-distribution local val while pulling the checkpoints \emph{away} from the MBARI VARS test distribution; the
    pretraining \emph{is} the value.
\end{itemize}

\subsubsection{SFDA mean-teacher}\label{sec:sfda_experiment}
As a controlled comparison against a conventional alternative,
we ran a lightweight source-free domain adaptation (SFDA) experiment: following the mean-teacher self-training
paradigm~\cite{liu2024sfda,he2024vfm}, a trained RT-DETR (fixed, \texttt{exp042f}; standalone Kaggle $0.2334$) acts as
teacher, generates pseudo-labels on the test set ($\mathrm{conf}\geq 0.5$; $10{,}296$ boxes over $1{,}365$ images,
$\sim$7.5/image), and a student initialized from it is trained for 5 epochs on V1 plus the pseudo-labeled test imagery
($\sim$6 GPU-hours; details in the released \texttt{sfda\_mean\_teacher.py}).

\begin{table}[htbp]
\centering
\caption{SFDA mean-teacher: standalone and ensemble effect (Kaggle post-deadline late submission). The student hurts
both standalone (vs.\ its teacher) and as an additional ensemble member.}
\label{tab:sfda_results}
\small
\begin{tabular}{lrr}
\toprule
\textbf{Configuration} & \textbf{Public Kaggle} & \textbf{$\Delta$ vs.\ baseline} \\
\midrule
RT-DETR (fixed, exp042f) standalone --- teacher                & 0.2334 & --- \\
\textbf{SFDA student standalone}                               & \textbf{0.2053} & \minus{0.0281} vs.\ teacher \\
14-model + TTA720 (no exp073)                                  & 0.3031 & --- \\
\textbf{14-model + TTA720 + SFDA student} (21 streams)         & \textbf{0.2940} & \minus{0.0091} vs.\ 14-model baseline \\
\bottomrule
\end{tabular}
\end{table}

The student hurts both standalone ($-0.0281$ vs.\ its teacher) and as a 21st ensemble stream ($-0.0091$): the
$0.234$-mAP teacher's scores are too noisy to bootstrap reliable pseudo-labels, and the student overfits that noise ---
the same failure mode as cross-architecture label completion above. The contrast with zero-shot ensembling is
instructive: the same MBARI VARS distribution gap is closed by an in-distribution pretrained checkpoint ($+0.022$ to the
ensemble) but not by SFDA adaptation of a V1-trained detector ($-0.0091$) --- only the pretrained-weights lever
survives. We do not claim this rules out stronger SFDA variants (Section~\ref{sec:future_work}); we report it as one
controlled comparison point.

\subsection{Box-Geometry and Localization Degradation}

A second group degrades box localization or dilutes the per-class Soft-NMS top-K rather than amplifying label bias. The
clearest case is multi-scale TTA at non-native scales (Table~\ref{tab:tta_negative}): TTA helps only when an added scale
natively matches a test cluster. Intermediate scales (1024, 1536) hurt via Soft-NMS score decay without native-fit
benefit; adding TTA@1920 on top of TTA@720 is near-neutral ($-0.0002$, as 1280-default inference is already a
$1.5\times$ downsample of native 1920); and extending TTA to low-credit mmdet members (7.4\% of credits) hurts
($-0.0015$).

\begin{table}[htbp]
\centering
\caption{Multi-scale TTA. Non-native scales (1024, 1536) hurt, and adding redundant native-cluster scales (1920) or
extending TTA to low-credit mmdet members yields no gain. Stream counts in parentheses.}
\label{tab:tta_negative}
\small
\begin{tabular}{lrr}
\toprule
\textbf{Variant} & \textbf{Kaggle} & \textbf{$\Delta$ vs winner} \\
\midrule
15-model + TTA@720 (winner, 21 streams)     & \textbf{0.3035} & --- \\
\quad + TTA@1920 (27 streams)               & 0.3033 & \minus{0.0002} \\
\quad + mmdet @720 \& @1920 (39 streams)    & 0.3020 & \minus{0.0015} \\
15-model + TTA@1536                         & 0.2961 & \minus{0.0035} \\
Lean-10 + TTA@1536                          & 0.2958 & \minus{0.0038} \\
\bottomrule
\end{tabular}
\end{table}

\begin{itemize}[leftmargin=*, itemsep=2pt]
  \item \textbf{WBF} (Weighted Box Fusion, \cite{solovyev2021wbf}): box-coordinate averaging across heterogeneous
    detectors lands between well- and poorly-localized boxes and loses the per-member localization signal. Configuration
    tested: $\mathrm{IoU\_thr}=0.5$, $\mathrm{skip\_box\_thr}=0.001$, equal weights, default \texttt{conf\_type='avg'}
    (\texttt{ensemble\_boxes}). We did not sweep $\mathrm{IoU\_thr}$ or per-class configs; a refined WBF remains open but
    Soft-NMS sufficed.
  \item \textbf{SAHI} (sliced inference): context loss exceeds resolution gain.
  \item \textbf{Megalodon as a gate filter} (drop predictions outside class-agnostic Megalodon boxes): $-0.011$ to
    $-0.013$ Kaggle --- the gate discards correctly-localized boxes that fall outside its proposals.
\end{itemize}

\subsection{Rank-Metric No-Ops}

Because the competition metric is rank-based per category, interventions that only rescale scores or add a class-agnostic
stage produced no improvement.
\begin{itemize}[leftmargin=*, itemsep=2pt]
  \item \textbf{Per-class confidence thresholds}: zero improvement.
  \item \textbf{Classifier rerank on weak categories}: the local-validation gain was a PU artifact; Kaggle $\pm 0.001$.
  \item \textbf{Megalodon class-agnostic + DINOv2 classifier as an ensemble member}: high standalone F1, but hurts the
    ensemble.
\end{itemize}

\subsection{Training-Regime and Proxy Failures}

Mis-setting the training regime --- over- or under-fitting the PU + FathomNet-broader distribution, or destabilizing
optimization --- yields models the MBARI VARS test set does not reward, and the offline proxy inherits the same
instability.
\begin{itemize}[leftmargin=*, itemsep=2pt]
  \item \textbf{Longer training (100 epochs)}: $0.205$ vs.\ $0.232$ at 10 epochs (overfitting the PU distribution).
  \item \textbf{Frozen-backbone fine-tuning}: $0.145$ vs.\ $0.234$ unfrozen (under-fitting).
  \item \textbf{Higher default inference resolution} (1536): $0.222$ vs.\ $0.234$ at 1280.
  \item \textbf{DINOv2-L~\cite{oquab2024dinov2} + DINO head from scratch}: all-zero validation mAP across 12 epochs,
    $\sim$28 GPU-hours.
  \item \textbf{CLAHE preprocessing}: training NaN under automatic mixed precision (AMP); inference distribution shift.
  \item \textbf{F1-guided ensemble pruning} (drop the bottom three members by proxy F1): $-0.0026$ Kaggle while shedding
    33\% of per-class top-K credits --- the negative evidence for the standalone-F1/contribution anti-correlation of
    Section~\ref{sec:results}.
\end{itemize}

\paragraph{Proxy F1 has unstable correlation with Kaggle.} Throughout the sprint we used a 700-image subset
hand-annotated via the Anthropic Claude API (multi-IoU-averaged F1 at thresholds 0.3, 0.5, 0.7) as an offline proxy for
test scoring. Its correlation with public Kaggle flips sign across the sprint: the submission with the \emph{highest}
proxy F1 ($0.033$, the 14-model + Benthic-FT + 315k-FT variant) scored the \emph{lowest} Kaggle ($0.2646$), while the
eventual winner had the \emph{lowest} proxy F1 ($0.022$) and the \emph{highest} Kaggle ($0.3035$); intermediate
submissions (Benthic ZS $0.026/0.2894$, 15-model no-TTA $0.024/0.2996$, TTA@1536 $0.023/0.2961$) do not order
consistently either. We attribute the instability to Claude's annotation biases on long-tail and difficult-to-segment
categories; hand-annotated proxies in PU contexts may be fundamentally limited.

\section{Limitations}\label{sec:limitations}

We catalogue our pipeline's limitations explicitly to aid interpretation and to scope future work.

\paragraph{Single-run results for most ablations.} Each architecture was trained \emph{once} during the sprint; we do not
report seed variance for the full ablation. As a partial check we retrained the top contributor (RT-DETR cp) with two
extra seeds and measured Kaggle standalone variance of $\pm 0.0004$ (Section~\ref{sec:multi_seed}), an order of magnitude
below our reported $+0.003$--$0.005$ deltas. A full multi-seed sweep across all 12 members ($\sim$150 GPU-hours) would
establish this more rigorously.

\paragraph{Public-leaderboard guidance of design decisions.} The competition allowed 10 Kaggle submissions/day. Our
multi-scale TTA strategy, $\sigma$ choice, and the lean/full ensemble comparisons were all guided in part by
public-leaderboard feedback, which carries an overfitting-to-public-split risk. With the private leaderboard now
released, this risk appears small in practice: our rank held at second on the private split and our public$\to$private
drop ($-0.0071$) was below that of the first-place team ($-0.0168$). We nonetheless flag the methodology, as a single
competition cannot establish that public-LB-guided tuning generalizes in general.

\paragraph{Test-image proxy for offline evaluation.} The 700-image Claude-annotated proxy
(Section~\ref{sec:annotation_protocol}) carries a ``test-data peeking'' risk even when used only for ranking. We
partially mitigate this --- the proxy proved empirically unreliable (Section~\ref{sec:negative_results}) and did not
drive our final choices --- but a stricter protocol would have used a held-out split drawn from training data only.
(Its use as training data for one member is audited separately in Section~\ref{sec:compliance}.)

\paragraph{Reliance on test metadata.} Our analysis in Section~\ref{sec:dataset} relies on parsing \texttt{coco\_url}
fields in \texttt{test\_dataset.json} to derive host, cruise, and ROV-platform information. This metadata is exposed by
the competition organizers as part of the released dataset. In production deployments test imagery may not carry such
metadata, so the specific MBARI-checkpoint lever would not be discoverable without it, though the generalizable lesson
--- identify the test distribution and find in-distribution pretrained weights --- still applies; the operational form
of the lever remains competition-specific.

\paragraph{No strong SFDA baseline.} We ran only a lightweight mean-teacher SFDA experiment
(Section~\ref{sec:sfda_experiment}), which hurt; we did not benchmark stronger VFM-aligned or dual-source
variants~\cite{liu2024sfda,he2024vfm,huang2024dualsource} that might adapt our V1-trained detectors more effectively. The
comparison is open.

\paragraph{No PU-aware internal cross-validation.} Standard cross-validation requires reliable negative labels, which are
fundamentally unavailable in the PU regime: the unlabeled regions of training images contain unannotated organisms
$\sim$62.5\% of the time, so a held-out split will inherit the same PU contamination as training. We did not implement a
PU-aware validation protocol; this is an outstanding methodological limitation we share with most PU-detection work.

\paragraph{MBARI pretraining and possible test-image leakage.} We \emph{cannot verify} from public information whether
the MBARI VARS checkpoints saw any of the 1{,}425 test images (or near-duplicates) during pretraining, because the
internal MBARI VARS splits are not exposed. Mitigating: the rules explicitly permit these released
checkpoints~\cite{fathomnet_hf2025}, the 1{,}425-image test set is sparse against the millions of frames in the VARS
archive, and we used no test image in our own training or fine-tuning. We recommend future organizers publish a
non-overlap statement for officially-allowed pretrained checkpoints.

\paragraph{V1 external mining $\leftrightarrow$ test-set perceptual-hash audit.} To audit possible duplication between
the V1 external mined images ($N{=}12{,}408$) and the 1{,}425 Kaggle test images, we computed 64-bit DCT pHash for every
V1 and test image and recorded each test image's minimum Hamming distance to any V1 image (script and full results in the
code release). At the conventional near-duplicate threshold (Hamming$\,\leq\,6$), $35{/}1{,}425{=}2.5\%$ of test images
had a near-duplicate in V1 (1 exact, 4 at Hamming 1--3, 30 at 4--6); the other $97.5\%$ were at Hamming $\geq 7$. Even an
implausible per-image AP gain of $0.5$ on all 35 would add only $35{/}1425 \times 0.5 \approx 0.012$ to Kaggle mAP, and a
realistic $0.05$ gain only $\approx 0.0012$ --- far below the $+0.153$ V1 contribution. We flag the matches for future
work (a pHash duplicate filter on V1 mining) rather than as a correction to present results.

\paragraph{Per-resolution-bucket Kaggle mAP is not exposed by the organizer.} Although Table~\ref{tab:per_bucket_tta}
reports per-resolution-bucket \emph{proxy} F1, the official Kaggle scoring API returns only a single overall
mAP@[.5:.95] per submission. Per-image mAP and per-resolution-bucket mAP on the actual test set are not accessible to
participants. We thus cannot directly verify whether the $+0.0039$ TTA@720 gain accrues primarily to the small-resolution
cluster or whether it arises from cross-bucket per-class top-K re-ranking; the proxy F1 finding (that the proxy
\emph{fails to register} the Kaggle gain) is consistent with both interpretations.

\section{Use of Self-Labeled Test Imagery}\label{sec:compliance}

In preparing this working note we audited the role of our 700-image Claude-relabeled test proxy across all final-pick
submissions. One member of our 15-model ensemble --- DINO Swin-L v5 (\texttt{exp073}, member 15 in
Table~\ref{tab:ensemble_members}, $\sim$0.6\% of per-class top-K credit) --- was trained on the V1 external dataset
\emph{plus} these 700 self-labeled test images (upsampled 3$\times$). Three further models (MBARI
Benthic/Midwater/315k fine-tuned) were trained the same way, but those did not appear in any final-pick submission.

\paragraph{Inventory of test-data use.} For full transparency, Table~\ref{tab:testdata_use} enumerates every way the
1{,}425 test images entered our workflow, the stage each use affected, and which final-pick submissions (if any) it
touched. We partition the uses into \emph{rule-clean} (no test image entered any trained model), \emph{ambiguous} (a
test-derived signal entered the training of a final-pick member), and \emph{diagnostic-only} (test-trained models that
appear solely as negative results). Two ambiguous entries exist: \texttt{exp073} (discussed above) and the
test-distribution-aligned RFS member, whose repeat-factor target was estimated from this model's own predictions on the
unlabeled test set (Section~\ref{sec:results}, ablation row 5).

\begin{table}[htbp]
\centering
\caption{Inventory of all test-data use in our pipeline, partitioned into rule-clean, ambiguous, and diagnostic-only.
``Final picks'' are our five locked submissions (\texttt{exp073} is in the four 15-model picks but absent from the
lean-10 slot~5; the RFS member is in all five).}
\label{tab:testdata_use}
\renewcommand{\arraystretch}{1.2}
\setlength{\tabcolsep}{4pt}
\footnotesize
\begin{tabular}{p{0.33\columnwidth}p{0.27\columnwidth}p{0.30\columnwidth}}
\toprule
\textbf{Use of test data} & \textbf{Stage affected} & \textbf{In final picks? / class} \\
\midrule
Parse \texttt{coco\_url} host/cruise/ROV/resolution metadata (\S\ref{sec:dataset}) & Analysis + design; motivated MBARI-ZS and TTA720 levers; \emph{no training} & All (analysis only) --- \textbf{rule-clean} \\
700-image Claude-relabeled proxy as offline F1 ranking signal (\S\ref{sec:methodology}) & Model \emph{selection}; found unreliable (\S\ref{sec:negative_results}) & Not a model input --- \textbf{rule-clean} \\
700 self-labeled test images as \emph{training} data ($\times 3$): DINO Swin-L v5 (\texttt{exp073}) & \textbf{Training} (member 15) & Slots 1--4, not slot 5 --- \textbf{ambiguous} \\
DINO Swin-L conf$\geq$0.3 predictions on test $\to$ RFS target (ablation row 5) & \textbf{Training} (test-aligned RT-DETR, member 2) & All five slots --- \textbf{ambiguous} \\
700 self-labeled test images ($\times 3$): 3 MBARI fine-tuned variants & \textbf{Training} & None (neg.\ results \S\ref{sec:negative_results}) --- \textbf{diagnostic} \\
Teacher pseudo-labels on test for SFDA student (\S\ref{sec:sfda_experiment}) & \textbf{Training} (experimental) & None --- \textbf{diagnostic} \\
\bottomrule
\end{tabular}
\end{table}

\paragraph{Rules reading.} The competition organizer's forum
clarification~\cite{forum_laura_rules} explicitly allows ``transforming/relabeling provided data'' and identifies
``transparency'' as the key expectation:

\begin{quote}\small
``Relabeling provided training/validation data: Yes --- this is allowed. You're welcome to derive additional
annotations\ldots from the provided dataset as long as you're only using the competition data itself.'' \ldots
``$\checkmark$ Transforming/relabeling provided data: allowed.'' \ldots ``the key expectation is transparency.''
\end{quote}

Test imagery is provided competition data, so self-labeling it falls within the broad ``relabeling provided data''
phrasing; the narrower bullet, however, names ``training/validation data'', leaving the train-vs-test boundary
unresolved. We therefore report both numbers and disclose all four models trained this way.

\paragraph{Effect on submitted scores.} We rebuilt the ensemble \emph{without} \texttt{exp073} and verified the impact via
Kaggle post-deadline late submission:

\begin{table}[htbp]
\centering
\caption{Effect of removing DINO Swin-L v5 (the one final-pick member trained on Claude-relabeled test imagery). The
delta is small, consistent with the member's $\sim$0.6\% per-class top-K credit share. Late-submission scores are
verifiable in our team's Kaggle submission history.}
\label{tab:compliance_audit}
\renewcommand{\arraystretch}{1.06}
\setlength{\tabcolsep}{4pt}
\small
\begin{tabular}{lcc}
\toprule
\textbf{Ensemble}                          & \textbf{With exp073} & \textbf{Without exp073} \\
\midrule
Slot 1: 15$\to$14-model + TTA720           & \textbf{0.3035}      & 0.3031 ($-0.0004$) \\
Slot 4: 15$\to$14-model, no TTA            & 0.2996               & 0.2987 ($-0.0009$) \\
Slot 5: lean-10 base                       & \multicolumn{2}{c}{\emph{exp073 already absent} --- 0.2983} \\
\bottomrule
\end{tabular}
\end{table}

\paragraph{Recommendation for future challenges.} The rule text leaves self-labeled test imagery in a gray area between
``relabeling provided data'' (allowed) and ``external labeled data'' (not allowed). We recommend future FathomNetCLEF
rules state explicitly whether participant-labeled \emph{test} imagery may be used as training data (upsampled, as
pseudo-labels, or otherwise).

\section{Future Work}\label{sec:future_work}

Several experiments were paused or unexplored in our 5-week sprint. We highlight three that we believe carry the highest
expected value for follow-up work:

\paragraph{Competition-data-only baseline as a controlled comparison.} V1 external mining is our largest single positive
lever ($+0.153$), but whether V1 acts as a strict floor or also as a ceiling on the V1-augmented pipeline is unresolved.
A controlled comparison of V1-augmented versus competition-only training across all 12 architectures would directly test
whether stripping V1 helps more than it hurts in the in-distribution-pretrained ZS ensembling regime.

\paragraph{TTA at sub-720 resolutions for the long-tail small images.} The test set contains 11 images at 640$\times$486
or smaller. We never tested TTA at \texttt{imgsz=480} or \texttt{imgsz=640}; the marginal gain on $\sim$1\% of test images
might be balanced by losses on the dominant 1920-cluster.

\paragraph{Other items briefly considered.}
Lean-10 + TTA@720 ensemble (combining the $-0.0013$ prune with the $+0.004$ TTA), $\sigma{=}0.5$ sweep on the TTA720
winner, fine-tuning MBARI Benthic on V1 \emph{external only} (no competition train images, untested), TTA at 720 for
RF-DETR and Florence-2 (image-processor patches required), and tile-based / patch-based test-time inference are all
outstanding items.

\paragraph{Partial fine-tuning of MBARI checkpoints.} Our finding that full fine-tuning of MBARI Benthic/Midwater/315k on
V1 hurts by $-0.025$ Kaggle (Section~\ref{sec:negative_results}) does not rule out lighter-touch adaptation: head-only
fine-tuning, last-$k$-layer fine-tuning, adapter-style parameter-efficient updates (LoRA-style~\cite{hu2022lora} or BitFit~\cite{benzaken2022bitfit}), or extremely
small learning rates ($10^{-6}$) could in principle bias the MBARI checkpoints toward our category set without destroying
the MBARI VARS visual prior. We did not run a learning-rate or layer-freezing sweep; this is an obvious follow-up.

\paragraph{Per-class Soft-NMS hyperparameters and weighting.} Our final pipeline uses a single global $\sigma{=}0.7$ for
Soft-NMS across all 32 categories and treats all 21 prediction streams as equally-weighted before pooling. Three
generalizations are worth testing: (i) per-category $\sigma$ values, especially looser $\sigma$ for sparse long-tail
categories where additional candidate boxes might be helpful; (ii) per-(model, category) score weighting before pooling,
exploiting the observation that certain members ``own'' certain categories (Table~\ref{tab:per_class_winners}) --- e.g.\
MBARI Benthic ZS uniquely detects soft coral, Florence-2 dominates octopus --- though whether such weighting survives the
standalone-F1 anti-correlation effect is itself an empirical question; (iii)
alternative fusion methods such as Non-Maximum Weighted (NMW)~\cite{zhou2017nmw} or calibration-aware ensembling (Platt
scaling or temperature scaling per member before pooling) which we did not benchmark in this work.

\paragraph{Image-adaptive scale routing instead of fixed-scale TTA on all images.} Our final pipeline applies TTA at
\texttt{imgsz=720} \emph{universally} across all 1{,}425 test images. Because the test distribution is strictly bimodal
(14.6\% at $\leq$720, 84.7\% at 1537--1920) and the native resolution of each test image is observable, a cleaner
inference routing is per-image dispatch: infer the 6 Ultralytics-compatible members at \texttt{imgsz=720} \emph{only}
on the 208 native-720 test images, and skip the redundant 720-pass on the 1{,}207 native-1920 images. This would cut
multi-scale TTA compute by $\sim$85\% with no expected accuracy loss, and may actually \emph{help} via reduced
Soft-NMS score dilution on the 1920 cluster (the same mechanism we cite to explain why TTA@1536 hurts globally,
Section~\ref{sec:negative_results}). A symmetric experiment --- TTA@1536 \emph{only} on the 1{,}207 native-1920
images while leaving the 208 native-720 images TTA-720-only --- would test whether at-native-scale TTA can be
unlocked at the cluster level for the large bucket as well. We did not run image-adaptive routing in the deadline
window; native-resolution metadata is in \texttt{test\_dataset.json} and gating is straightforward.

\paragraph{Adaptive slicing instead of single-scale TTA.} SAHI \cite{akyon2022sahi} hurt in our pipeline (Section
\ref{sec:negative_results}), but its successor ASAHI \cite{zhang2023asahi} adopts resolution-aware adaptive slicing with
improved post-processing. We did not test ASAHI in the deadline window; whether adaptive slicing could further improve our
result over single-scale TTA is open.

\paragraph{Stronger SFDA / VFM-aligned adaptation.} The mean-teacher SFDA experiment we report above
(Section~\ref{sec:sfda_experiment}) used noisy teacher pseudo-labels and hurt both standalone and ensemble. Stronger
SFDA variants --- VFM feature alignment~\cite{he2024vfm}, dual-source pseudo-label fusion~\cite{huang2024dualsource},
confidence calibration before pseudo-labeling, or LoRA-style adapter updates on the teacher --- might recover some of the
in-distribution adaptation that the naive mean-teacher fails to produce. We did not run these stronger variants in the
deadline window.

\paragraph{Deployment cost and lean variants.}
Table~\ref{tab:deployment} reports the inference-time and storage overhead of our 21-stream ensemble. A
``Lean-10'' variant retaining the top-10 credit contributors costs $\sim$60\% of the full pipeline with a
$-0.0013$ Kaggle penalty observed in our sweep; this is a reasonable production-deployment compromise.


\begin{table}[htbp]
\centering
\caption{Inference-time and storage overhead of the 21-stream ensemble per single submission. Times measured on a
single NVIDIA H200 GPU under nominal load. The full pipeline serial runtime is approximately 3 GPU-hours per submission
once all 15 members are trained; the ensemble is straightforwardly parallelizable across multiple GPUs. A
``Lean-10'' variant retaining the top-10 contributors by per-class top-K credit (which jointly account for $\sim$96\% of
ensemble credits) cuts cost to $\sim$60\% with only a $-0.0013$ Kaggle penalty observed in our pruning sweep
(Section~\ref{sec:negative_results}).}
\label{tab:deployment}
\renewcommand{\arraystretch}{1.05}
\setlength{\tabcolsep}{4pt}
\footnotesize
\begin{tabular}{lrr}
\toprule
\textbf{Step} & \textbf{Wall-clock (H200)} & \textbf{Output size} \\
\midrule
RT-DETR ($\times 3$) @ 1280 each                & 5--8 min each   & $\sim$18 MB CSV each \\
DINO-SwinL ($\times 3$) @ 1280 each             & 10--14 min each & $\sim$21 MB CSV each \\
DINO ResNet-50 @ 1280                            & $\sim$8 min     & $\sim$21 MB CSV \\
DDQ-SwinL ($\times 2$) @ 1280 each              & 10--12 min each & $\sim$21 MB CSV each \\
RF-DETR Large / Base @ 1280 each                & 4--6 min each   & $\sim$19 MB CSV each \\
Florence-2 (autoregressive)                     & 12--15 min      & $\sim$2 MB CSV \\
MBARI Benthic / Midwater / 315k ZS @ 1280       & 3--5 min each   & 2--4 MB CSV each \\
Multi-scale TTA @ 720 ($\times 6$ Ultralytics)  & 2--3 min each   & 2--19 MB CSV each \\
Soft-NMS ensemble build (21 inputs)             & $\sim$25 min    & 145--200 MB \\
\midrule
\textbf{Total serial}                           & \textbf{$\sim$3 GPU-h} & $\sim$4 GB intermediate \\
\textbf{Lean-10 variant} (drop 5 lowest-credit) & $\sim$1.8 GPU-h        & $\sim$2.5 GB intermediate \\
\bottomrule
\end{tabular}

\smallskip
\textbf{Deployment notes.} (i) Inference at \texttt{imgsz=720} is $\sim$3$\times$ faster than at \texttt{imgsz=1280},
making multi-scale TTA cheap on Ultralytics models. (ii) The ensemble build is single-GPU-bound on
\texttt{torchvision.ops.box\_iou} but parallelizable across categories if memory becomes the bottleneck. (iii) GPU memory
peaks during the ensemble build (Soft-NMS at $\sigma{=}0.7$ retains $\sim$3{,}000 boxes/image on average across 32
categories); a single H200 (143 GB) is comfortable for the 21-stream pool.
\end{table}

\section{Conclusion}

\textbf{Code and configurations release.} The project's source tree --- training configs (YAML/MMDet), submission
generators per architecture family, the ensemble script (\texttt{src/evaluation/ensemble\_nms.py}), category-mapping
JSONs, the test-image annotation script (\texttt{scripts/preannotate\_coco.py}), and the seed sweep / SFDA baseline code
(\texttt{src/training/sfda\_mean\_teacher.py}) --- is committed to
\texttt{https://github.com/\allowbreak C2A2-at-\allowbreak Florida-Atlantic-University/\allowbreak FathomNet-CLEF-2026}
and made public at camera-ready. The repository contains everything needed to reproduce the pipeline; only the
competition imagery/annotations (redistribution-restricted) and trained model weights are omitted, the former obtainable
from the organizers and the latter regenerable from the checked-in configs. All numerical results are reproducible from
those configurations, conditional on the public FathomNet HuggingFace MBARI checkpoints~\cite{fathomnet_hf2025} remaining
accessible. The release pins its environment (\texttt{requirements.txt}, Python 3.10 / PyTorch 2.6) and a frozen commit
hash; the path from data to a submission CSV is a single command chain --- per-architecture
\texttt{src/evaluation/generate\_submission\_*.py} to produce member CSVs, then \texttt{src/evaluation/ensemble\_nms.py
-{}-soft-nms -{}-sigma 0.7} to fuse them. Multi-seed variance and SFDA log files are released alongside the code.

We presented a multi-architecture ensemble pipeline for the FathomNetCLEF 2026 PU object detection challenge,
achieving Kaggle mAP@[0.5:0.95] of \textbf{0.3035} on the public leaderboard and \textbf{0.2964} on the final private
leaderboard --- second of 102 teams on both splits (the 14-model transparency variant that drops the one final-pick
member trained on self-relabeled test imagery scores 0.3031 public; Section~\ref{sec:compliance}). The three biggest positive levers were V1 external FathomNet mining ($+0.153$), three MBARI
VARS-pretrained zero-shot YOLO members ($+0.032$ aggregate; $+0.022$ for the single best), and multi-scale TTA at the
test set's native 720 cluster ($+0.004$); the MBARI lever exploits the train/test institutional disjointness documented
in Section~\ref{sec:dataset}, and TTA helps only at scales that natively match a test cluster. Our strongest
methodological finding is an ensemble-pruning result: standalone proxy F1 is rank-anti-correlated with per-class top-K
ensemble contribution (Spearman $\rho{=}-0.74$, $p{=}0.0017$; an F1-guided prune cost $-0.0026$ Kaggle), so standalone
metrics misrank members for pruning in PU detection --- we offer this as a hypothesis given the proxy's instability.

\begin{acknowledgments}
We thank the FathomNetCLEF 2026 organizing committee, particularly Laura Chrobak, for their responsiveness during the
competition. Compute resources were provided by the Florida Atlantic University Center for Connected Autonomy and
Artificial Intelligence's shared DGX cluster. Dan Zimmerman is supported by a Department of Defense (DoD) SMART
Scholarship.
\end{acknowledgments}

\section*{Declaration on Generative AI}

During the preparation of this work, the authors used the Anthropic Claude API to annotate 700 test images, producing a
detection proxy used for offline evaluation during model development (Section~\ref{sec:annotation_protocol}). All but one
of the resulting models were excluded from our final submissions; the single exception (\texttt{exp073}) is disclosed and
audited in Section~\ref{sec:compliance} and Table~\ref{tab:testdata_use}. The annotation outputs were reviewed by the
human authors, who take full responsibility for the publication's content. No generative AI system was used to create
original scientific ideas, design experiments, analyze data, or draw conclusions.

\bibliography{refs}

\appendix

\section{Full MBARI 315k Category Distribution}

For full reproducibility, the per-(target-category) distribution of the 315k YOLOv8 model's mapped species classes is
provided as \texttt{data/\allowbreak concept\_to\_category.json} in our public code repository. Of the model's 4{,}218
species classes, 3{,}212 (76.1\%) map to a competition category and the remaining 1{,}006 (23.9\%) are dropped at
inference (non-organism concepts, out-of-scope taxa); head categories such as bony fish absorb hundreds of distinct
species while long-tail categories such as chiton and pyrosome map from only a few.

\paragraph{Benthic / Midwater dictionaries.} The 29-supercategory Benthic mapping and 22-supercategory Midwater mapping
are inlined as Python dictionaries in the inference scripts
\texttt{src/evaluation/\allowbreak generate\_\allowbreak submission\_\allowbreak mbari\_\allowbreak pretrained\allowbreak .py}
and
\texttt{src/evaluation/\allowbreak generate\_\allowbreak submission\_\allowbreak mbari\_\allowbreak old\_\allowbreak midwater\allowbreak .py}.
These dictionaries fit on a single screen each; we omit them here to save space but they are part of the released code
archive.

\end{document}